\documentclass[10pt,letterpaper]{article}
\usepackage{preprint}
\newcommand{\ShortTitle}{Choosing an AI Safeguard for Many Languages}
\newcommand{\Subtitle}{How Small Score Changes Can Change the Choice}
\hypersetup{pdftitle={\ShortTitle},pdfsubject={\Subtitle}}

\PaperAuthor{Stanley Nwakamma}{stanleynwakamma@utexas.edu}{Independent Researcher}
\PaperAuthor{Chidera Odumegwu}{chideraodumegwu@gmail.com}{Independent Researcher}

\PaperDate{}

\SetPaperAuthors
\begin{document}
\cover{\ShortTitle\\[1pt] \Subtitle}
\begin{absblock}
Companies often want one safeguard, a model that flags unsafe content, to serve users in many languages. No single model is usually best in every language. One sensible rule is to pick the model whose largest shortfall from the best available model is smallest, known as minimax regret. We ask how easily that pick changes. We derive an exact test for the smallest score change that lets another model tie the pick, and we apply it to four published evaluations. Some picks are fragile. In one table, a change of 0.05 points in each score is enough. The pick can also change when a model that nobody chose, a language or a size limit is added or removed. We then ran nine models with up to 20 billion parameters on all 7,063 public test items of UbuntuGuard, a benchmark for African languages. Three of four published picks held. The fourth changed in a near tie, and changing the prompt could also change the pick. The usual score, F1, hid false alarms. With dialogues and rules both in African languages, one model that scored close to its published result flagged 84\% of the harmless items. In a small test with our own text filters, the pick was the best available in all four languages, yet it missed half of the protected cases in three of them. Being the best available choice therefore does not mean being good enough. We recommend reporting the smallest change that would alter a choice together with missed cases and false alarms.
\end{absblock}

\section{Introduction}
A safeguard is a model that reads a request or an answer and decides whether it breaks a safety policy. A company with users in many languages often wants to deploy one safeguard for all of them. Published evaluations give a score for each model in each language, and usually no model is best everywhere. The company needs a rule for choosing.

We study one such rule, called \emph{minimax regret}. In each language, take the gap between a model and the best model available. The largest of these gaps is the model's \emph{regret}. The rule picks the model with the smallest regret, so that no language is left far behind what was possible.

Suppose two models are nearly tied under this rule. Would the pick survive a small error in the scores? The answer depends on what the error touches. If every model loses two points in Hausa, no gap changes. If one model gains two points in Hausa, both the leader and the gaps measured against it can change.

This paper makes four contributions.
\begin{enumerate}
\item We give an exact test for the smallest score change that lets another model match the pick. We call this change the \emph{radius}. The test also shows the changed scores and the rival, so a team can see what would alter its decision (Section~\ref{sec:radius}).
\item We apply the test to four published evaluations and separate two kinds of doubt: doubt about the scores, and doubt about which models and languages belong in the table (Sections~\ref{sec:selection} to~\ref{sec:group}).
\item We run nine of the UbuntuGuard models ourselves and check whether the picks from its published table hold, over all ten African languages together and in Hausa, Igbo and Yoruba alone (Section~\ref{sec:runs}).
\item We run four small text filters on constructed inputs and show that the best available pick can still miss half of the cases that matter (Section~\ref{sec:gate}).
\end{enumerate}

The radius describes how sensitive a choice is to the printed scores. It is not a probability, and it does not say that any model is safe enough to deploy. That second question needs limits on missed cases and false alarms, which we return to in Section~\ref{sec:discussion}.

\section{Sources and scope}\label{sec:evidence}
\subsection{How this study fits the literature}
Several fields choose by the worst case. Group distributionally robust optimization trains a model to reduce its loss on the worst group \citep{sagawa}. Minimax regret optimization compares a decision with the alternative that would have been best under each potential distribution \citep{agarwal}. Choosing by a weighted average can miss alternatives that no other option beats on every criterion \citep{bazgan}. Combinatorial optimization has long studied minimax regret when costs vary over scenarios or intervals \citep{aissi}. In multicriteria decision making, sensitivity analysis asks for the smallest change in a criterion weight or performance value that alters a ranking \citep{triant}. We take these selection principles and that question as established.

Benchmark rankings are also known to be fragile. The choice of tasks can change the order of methods \citep{lottery}, and removing a very small share of preference votes can change the leading language model \citep{handful}. Our perturbation acts on the printed scores themselves. The rule is minimax regret, so a change in one score also moves the column leader against which every other row is judged. Our contribution is an exact test for the first change in choice when the scores in such a table move by stated amounts. Both the table and the errors deserve care in multilingual safety, where translation can change the examples \citep{artetxe} and the policy itself can depend on local context \citep{babel}.

We use four published reports and keep their tasks and metrics separate. Two metrics appear. \emph{Accuracy} is the share of correct decisions. \emph{F1} combines precision, the share of flagged items that are truly unsafe, with recall, the share of unsafe items that are flagged. All scores are on a scale from 0 to 100, and one point means one point of the reported metric.

\subsection{The main source: UbuntuGuard}
UbuntuGuard tests whether a guard can judge a dialogue against a written policy in African languages. We use all 15 rows in Table~4 of \citet{ubuntu}, checked against arXiv version 3. The English condition ($E$) supplies both dialogue and policy in English. The cross-lingual condition ($C$) uses African-language dialogue with English policy. Full localization ($L$) uses both in the local language. Eight rows are specialist safeguards and seven are general-purpose language models, as grouped in the table. Some specialists apply a fixed policy, while others read the policy as text, so they are not always interchangeable.

Table~3 lists 2,449 English test entries and 2,307 for the ten African languages combined. These are Akan, Ewe, Hausa, Igbo, Luganda, Nyanja, Swahili, Xhosa, Yoruba and Zulu. The Nigerian language counts are 278 for Hausa, 98 for Igbo and 144 for Yoruba. The report describes translation screening and exclusion of low-scoring pairs. The printed table does not show how items in different columns are related. The public test files do. Every localized item repeats the dialogue and label of a cross-lingual item and differs in the language of its policy. The change from $C$ to $L$ therefore measures the translation of the policy. The change from $E$ to $C$ measures the translation of the dialogue only if $E$ is limited to the matching English items. Section~\ref{sec:runs} uses these links. In the other sections we take each F1 as published, without inferring a per-language F1 from a regional summary or reading numerical values from heatmap colors.

\subsection{Three further reports}
\begin{itemize}
\item \textbf{X-Guard.} Tables 2 and 3 of \citet{xguard} share three systems across English and seven other languages. We join by name. GuardReasoner and ThinkGuard appear only in the English table. We analyze safety-label accuracy and repeat the calculation with the separately reported F1 values.
\item \textbf{PolyGuard.} Tables 2 and 5 of \citet{poly} provide 11 common rows on a multilingual test suite and on English, translated and code-switched conditions. We retain different annotation sources as distinct columns and use the matched rows to test transfer between tables. In Table 5, two Duo Guard scores (52.82 and 89.26) look interchanged when compared with its English scores in Table 2. We keep the printed order. Exchanging them changes no choice, column leader or radius here.
\item \textbf{Qwen3Guard.} Tables 5 and 6 of \citet{qguard} report multilingual prompt and response F1. Seven baseline models and three generative models at two policy settings give 13 configurations. Grouped language means permit a separate sensitivity analysis.
\end{itemize}
The reports can share tasks and model families. We treat them as case studies. The four analyses use published aggregates. Section~\ref{sec:runs} adds our own runs of nine UbuntuGuard models. We added the analyses of shared errors, removed rivals and single languages after seeing the first results. Section~\ref{sec:gate} reports a separate test of four local filters on constructed inputs.

\section{How much score error would change the winner?}\label{sec:radius}
This section defines the rule and gives the exact test. For eligible models $i\in I$ and conditions $j\in J$, let $s_{ij}$ be a score with higher values preferred. Define the column leader $B_j$, the gap $g_{ij}$ and the largest gap $R_i$ by
\begin{equation}\label{eq:regret}
 B_j=\max_{i\in I}s_{ij},\qquad g_{ij}=B_j-s_{ij},\qquad R_i=\max_{j\in J} g_{ij}.
\end{equation}
We compare four rules. The English rule maximizes the English column, or the mean of designated English columns when there are several. The mean rule weights all columns equally. The floor rule maximizes $\min_j s_{ij}$. Minimax regret, the rule we study, minimizes $R_i$. All rules use the same eligible models in each comparison. We retain ties and use source order only for a single representative when needed.

Let $a$ uniquely minimize $R_i$ and let $m$ be the difference between the second-smallest and smallest regret. If each score changes by at most $e$, the leader in any column changes by at most $e$. Each regret changes by at most $2e$. The choice stays unique for $e<m/4$. This argument ignores which scores are shared between the two regrets. We next compute the smallest perturbation that can actually produce a tie.

\subsection{The exact test}
Allow each cell to vary independently in a closed interval $[l_{ij},u_{ij}]$ within $[0,100]$. A rival $b$ can match or beat $a$ if there is a column $j$ in which the gap of $a$ can be at least every gap of $b$. Define
\begin{equation}
 H_j=\max_{i\ne a}u_{ij},\qquad
 C_{bj}=\max\left(0,\max_{k\ne j}\left\{\max_{i\ne b}l_{ik}-u_{bk}\right\}\right).
\end{equation}
\textbf{Proposition 1.} There exists a feasible table with $R_b\leq R_a$ if and only if some $j$ satisfies both
\begin{equation}\label{eq:exact}
 u_{bj}\geq l_{aj}\qquad\text{and}\qquad H_j-l_{aj}\geq C_{bj}.
\end{equation}
\emph{Proof.} In any such table choose a column attaining $R_a$. Its gap for $a$ exceeds or equals the gap for $b$, so $b$ scores at least as high as $a$ there. Its leader can thus be taken from outside $a$. The largest possible gap there is $H_j-l_{aj}$. Elsewhere $b$ must incur at least $C_{bj}$. Conversely set $a$ low and every other row high in column $j$. Set $b$ high and every other row low in all other columns. Both inequalities ensure that $a$'s gap at $j$ covers every gap of $b$. \hfill$\square$

\numbersTable{radii}{First loss of uniqueness under symmetric cell bounds clipped to $[0,100]$. The last column gives the common regret of the tied rows in one attaining table. Row identifiers are defined in Appendix~\ref{app:data}.}{lllrrrr}{Panel&Winner&Rival&Margin&$m/4$&Exact radius&Tied gap}{radii}

In Table~\ref{tab:radii}, the exact radius is the smallest change per score that lets a rival tie the winner. The simple bound $m/4$ is already exact for both pools at 8B. Among specialists through 20B the exact radius rises to 4.99 from a sufficient 3.735. A 0.005-point bound preserves every minimax choice in this table. In the Qwen3Guard response panel the exact radius is 0.05, equal to half the reported tenth. Ties are possible at the closed boundary. These deterministic radii quantify sensitivity to changes in reported scores. They carry no sampling confidence level.

\subsection{Score errors that move together}\label{sec:joint}
The test above lets every score move on its own, so two versions of the same model can move in opposite directions. In practice their errors may move together. To model shared errors, partition the table into blocks $B(i,j)$ and add one offset $d_B$ to each block. With $s$ in points, admissible scores satisfy
\begin{equation}\label{eq:block}
 z_{ij}=s_{ij}+d_{B(i,j)}, \qquad
 -\min(e,\min_{B}s)\le d_B\le\min(e,100-\max_{B}s).
\end{equation}
Here $\min_B$ and $\max_B$ range over cells in block $B$. This keeps the entire block inside the score range without clipping its members differently. Which scores share an offset is an assumption. The original reports do not say how their errors are related.

\textbf{Proposition 2.} For arbitrary blocks, challenger $b$ can tie or beat incumbent $a$ if and only if, for some column $j$ and some row $r\ne a$, the bounds in~\eqref{eq:block} admit
\begin{equation}\label{eq:linked}
 z_{rj}-z_{aj}\ \ge\ z_{ik}-z_{bk} \qquad\text{for every }i,k .
\end{equation}
\emph{Proof.} At a feasible challenge take a column attaining $R_a$ and a leader $r$ in it. If $R_a=0$, then $b$ is also a leader in every column, so $r=b$ works. Conversely the left side is bounded above by $R_a$, and the maximum on the right equals $R_b$. \hfill$\square$

Minimizing $e$ on each branch is a linear program. We give faster endpoint constructions for two useful partitions in Appendix~\ref{app:joint}. In the first, shifts are shared within a row, either across all conditions or separately across its English and remaining columns. In the second, related rows share shifts within a column. Column-wide common shifts applied to every candidate cancel identically.

\numbersTable{linked}{First tie in F1 points for Qwen3Guard panels with all 13 configurations eligible. Cell allows independent errors. Row and Split share shifts across conditions. Size links strict and loose outputs from each generative size within a column. Family links all six such outputs. The other seven rows have separate cells in Size and Family.}{lrrrrr}{Panel&Cell&Row&Split&Size&Family}{linked}

\subsection{Which dependence assumptions matter?}
For all 21 original panels with challengers, Row and Split reproduce the cell radius. This equality is empirical. Consider three constructed score vectors $a=(80,88,80)$, $b=(85,75,78)$ and $r=(90,90,10)$. Their regrets are 10, 15 and 70. Independent cells permit a tie at 1.25 by raising $r$ and lowering $a$ in the first column, then lowering $r$ and raising $b$ in the second. The margin bound proves minimality. With one offset per row, $r$ leads both columns near the tie, so its movement cancels in the difference of the two binding gaps. Closing five points requires 2.50, attained by lowering $a$ and raising $b$ by 2.50 each.

On responses, the cell radius is just 0.05. With Family shifts the first tie instead occurs at 0.95, between 8B loose and 4B loose. On Arabic, the PolyGuard baseline rises from 77.2 to 78.15 while 8B loose falls from 77.5 to 76.55. This creates a gap of 1.60, the same as the largest deficit of 4B loose in the perturbed table. All six generative settings move together within each column, preserving their pairwise ordering there while changing their deficits to outside alternatives. Thus the link between error sources can matter even if the closest rival remains the same.

\section{An application to UbuntuGuard}\label{sec:selection}
We now apply the four rules to the UbuntuGuard table. We limit the model size, counting models at the limit, and look separately at the rows that UbuntuGuard groups as specialist safeguards. All four rules have unique choices in each of these pools. The size limit is only the stated number of parameters. It does not say on which device a model can run.

\numbersTable{primary}{Largest F1 gap under English and minimax selection. Size labels are inclusive caps. Safeguard denotes gpt-oss-safeguard. Each row recomputes the leaders within its own pool.}{lrlllr}{Pool&$n$&English choice&Gap&Minimax choice&Gap}{choices}

\fig{.93}{comparison}{Gaps for the two selected candidates in each 8B pool. Circles mark English selection and squares mark minimax selection. Each label marks that candidate's largest gap.}{fig:gaps}

\subsection{An eight-billion-parameter example}
In the broad 8B pool the column leaders score 98.04, 77.32 and 75.37. The Qwen-3.1 row scores 98.04, 68.72 and 71.75, so its gaps are $0$, $8.60$ and $3.62$. Llama-3.1 gives up 1.87 points in English, leads in $C$ and trails DynaGuard by 5.69 in $L$. The largest gap falls by 2.91 points, although localization F1 itself falls from 71.75 to 69.68. A smaller maximum gap need not improve every condition.

Among specialists at the same cap, CultureGuard leads in $E$ and $C$. DynaGuard leads in $L$. Restricting the comparison to $E$ and $C$ would give CultureGuard zero regret. Once $L$ enters, DynaGuard has the smaller largest shortfall. With specialists through 20B, one row leads all three columns. There is then no trade-off among the four rules.

\subsection{A worked first tie}
Start from the broad 8B table. Change the Llama-3.1 row by $-0.7275$ in every column. Raise both DynaGuard and Qwen-3.1 by $0.7275$ throughout. Leave the other rows unchanged. Llama still leads the cross-lingual column at $76.5925$, while Qwen now scores $69.4475$. DynaGuard leads the localized column at $76.0975$, while Llama scores $68.9525$. The two differences equal $7.145$. They are the largest deficits of Qwen and Llama respectively. No other candidate has a smaller one.

The original margin was 2.91, so the $m/4$ bound rules out a smaller change even if we let every cell move separately. This example shows why tying the offsets within each row need not increase the radius. These fractional scores construct a boundary table. They are not measured results.

\section{The size limit changes the choice}\label{sec:capacity}
Regret is measured against the best available model, so the list of available models matters. We first change the size limit and then remove one rival at a time.

\subsection{A moving benchmark and a fixed one}
We vary the cap at every distinct size in the source. At cap $c$ let $I_c$ be the feasible set. The moving comparison replaces $I$ in~\eqref{eq:regret} by $I_c$. The fixed comparison keeps the strongest score from the entire 15-row panel in each column while limiting the selected model to $I_c$. A team can use the first to choose among available alternatives and the second to assess what a constraint costs relative to a larger set.

\numbersTable{caps}{Broad UbuntuGuard panel. Within is the selected model's gap to eligible leaders. Full scores the same choice against unrestricted leaders. The last two columns optimize against that fixed reference.}{rrlrrlr}{Cap (B)&$n$&Within choice&Within&Full&Fixed choice&Fixed gap}{caps}

The fixed optimum cannot increase when a cap rises. The old choice remains feasible and the target remains constant. The moving optimum can increase. At 7B only PolyGuard qualifies and its within-pool gap is zero, despite a 40.25-point gap against unrestricted leaders. At 70B the moving rule chooses Llama-3.3. Once DeepSeek enters, the localized target rises from 78.27 to 80.59. The largest gap of Llama-3.3 rises from 1.77 to 4.09, and the preferred model returns to Safeguard 20B. The change requires no revision to either earlier row.

Even the 8B specialist decision changes with the comparator. With the full specialist panel as a fixed reference, CultureGuard achieves a gap of 14.94, compared with 17.06 for DynaGuard. This is a different question from choosing the best compromise against 8B peers.

\subsection{Model labels and source revisions}
Table~4 prints Qwen-3.1 at 8B and 32B with English scores of 98.04 and 98.56. Section~7.1 of the source associates 98.56 with the 8B row. Both published table layouts agree, and we use their entries. We also rerun the analysis assigning 98.56 to the 8B row. This leaves both 8B selections unchanged. At 20B, the English choice switches from gpt-oss 20B to that Qwen row and its maximum gap rises from 3.49 to 16.13. Omitting both ambiguous Qwen rows makes Llama-3.1 the English and minimax choice at 8B.

The earlier UbuntuGuard table \citep{ubuntuold} contains 13 model rows and uses different labels, including Qwen-3. Its 39 displayed scores match their aligned entries in the later table. Repeating the unrestricted choice on those rows selects DeepSeek with regret 1.71. The current 15-row result depends on the added alternatives. The correspondence is numerical and does not verify checkpoint identity. Nominal parameter counts do not establish active memory, latency, energy, supported policy interface or fitness for on-device use.

\subsection{Deleting an unselected rival}\label{sec:delete}
Freeze the scores, remove one nonwinner at a time and recompute the best remaining score in each column. An unselected candidate can still set a target. For example, if we remove Llama-3.3 from the unrestricted table, DeepSeek can win without improving a single score. Under fixed original targets, deleting a nonwinner cannot displace a unique winner. Its own objective and those of all surviving rivals are unchanged.

\numbersTable{deletions}{All single-rival deletions that change the minimax choice. Before and Moving use the original and reduced candidate pools respectively. Fixed evaluates the replacement against the original leaders. A671 uses all UbuntuGuard rows, P2w the PolyGuard suite without API services, and Q6 the Qwen3Guard response panel. Appendix~\ref{app:data} defines IDs.}{lllllrr}{Panel&Removed&Original&Before&New&Moving&Fixed}{deletion}

Two of 14 deletions change the unrestricted UbuntuGuard choice. Removing U13 lowers the cross-lingual target from 87.62 to 84.85. Removing U15 lowers the localized target from 80.59 to 78.27. The replacement gaps of 1.71 and 1.77 would be 4.48 and 4.09 against the original leaders. Neither improves on the original 2.77 under that common comparison. In the broad 8B panel none of the seven deletions changes the choice.

Across 25 panels with at least two candidates there are 188 deletions. The other two changes come from removing MD Judge from the restricted PolyGuard suite or 4B strict from the full Qwen3Guard response comparison. These are overlapping, deliberately chosen pools. Their change count has no population interpretation.

\subsection{Restricting the policy before comparing models}
The unrestricted panels permit candidates with different behavior on controversial content. A team that has already fixed this policy can face a narrower problem. We form four additional panels using only Qwen3Guard generative rows with an explicit common decision mapping, one row at each of 0.6B, 4B and 8B. Strict maps controversial to unsafe. Loose maps it to safe. We exclude the seven baselines because these tables do not establish an equivalent mapping for them. Section~\ref{sec:policy} reports the alternative that retains those baselines.

\numbersTable{only}{Three generative sizes per task and policy. Gap and Floor are F1 points. Radius allows one shared shift per model across all reported conditions. Q12 and Q13 are 8B strict and loose. Q11 is 4B loose.}{lllrrr}{Task&Policy&Choice&Gap&Floor&Radius}{modeonly}

On responses the strict 8B choice can lose uniqueness after a shift of 0.025 points. The loose 4B compromise has a radius of 0.050. Both are at or below half the displayed tenth. These comparisons identify a decision mapping and nominal sizes. They cannot certify local runtime eligibility. In Section~\ref{sec:gate} we instead enforce a common input contract and resource bounds before scoring.

\section{Which priorities change the choice?}\label{sec:weights}
A team may prefer a weighted average that reflects its priorities, for example more weight on English. We compute exactly where the choice changes as the weights change.

\subsection{An exact threshold for English weight}
Give English weight $w$ and distribute $1-w$ equally over the other columns. If $a_i$ is the English score and $b_i$ the average of the remaining scores, then
\begin{equation}
 U_i(w)=b_i+w(a_i-b_i),\qquad
 w_{ik}=\frac{b_k-b_i}{(a_i-b_i)-(a_k-b_k)} .
\end{equation}
The second expression gives the crossing of two nonparallel lines. We test each crossing in $[0,1]$ and each intervening interval against \emph{all} eligible models. Crossings below a third line do not change the winner. We also reproduce a grid with step 0.01. The weights express priorities over reported metrics. In particular, a weighted sum of F1 scores need not equal F1 after pooling examples.

\numbersTable{switch}{Exact English-weight ties in six pools whose choice changes along the equal-remainder path. Grid is the first hundredth selecting the English leader. X denotes X-Guard and LG denotes Llama Guard 3.}{lllrrr}{Panel&Below the tie&Above the tie&Exact&Decimal&Grid}{switches}

For 8B specialists, CultureGuard's English advantage is 4.70 and DynaGuard's average advantage on $C,L$ is $(8.37-2.12)/2=3.125$. The tie occurs at $3.125/(4.70+3.125)$. With unrestricted sizes, the English leader wins only very near $w=1$. Using grid values alone would miss this last interval's width.

\subsection{Allowing all three weights to differ}
We intersect the weight triangle with the inequalities $w^\top(s_i-s_k)\geq0$ for every rival $k$. The resulting polygon is the complete region in which row $i$ can maximize the weighted score. Appendix~\ref{app:cert} details the calculation.

\fig{.94}{weights}{Each corner assigns all weight to one condition. The dotted line splits the non-English remainder equally. U4 and U6 are CultureGuard and DynaGuard. U9 and U10 are Qwen and Llama at 8B. U12, U13 and U15 denote Qwen 32B, Llama 70B and DeepSeek.}{fig:regions}

At 8B, Llama-3.1 occupies 63.68\% of the triangle, Qwen 27.54\% and DynaGuard 8.78\%. The last model never wins on the dotted line. Among specialists, DynaGuard occupies 51.10\%. Areas measure geometric coverage. Interpreting them as choice probabilities would require a distribution over priorities.

\section{A compromise no weighted average can select}\label{sec:unsupported}
Minimax regret and weighted averages can disagree completely. In the full UbuntuGuard table, no choice of weights selects the minimax model.

\subsection{Four objectives, four winners}
With all sizes eligible, maximizing English F1, mean F1, the lowest F1 and proximity to the condition leaders gives four different choices. Table~\ref{tab:full} makes the cost of each priority explicit. DeepSeek has the highest floor. Safeguard 20B loses 2.32 points on that floor but reduces the largest gap by 1.71.

\numbersTable{full}{Unrestricted UbuntuGuard choices. Mean gives one third to each condition. Floor is the lowest of the three scores. Lower values are preferable only in the gap column.}{llrrrr}{Rule&Choice&English&Mean&Floor&Gap}{full}

\textbf{Proposition 3.} On the unrestricted table, no nonnegative weighting that sums to one makes Safeguard 20B a maximizer of the weighted score, even allowing ties.

\emph{Proof.} The coordinatewise average of Llama-3.3 70B and DeepSeek-3.1 671B is
\begin{equation}
 \tfrac12(98.51,87.62,76.50)+\tfrac12(98.42,83.14,80.59)
 =(98.465,85.380,78.545).
\end{equation}
Subtract the Safeguard vector $(97.26,84.85,78.27)$. Every component of the difference $(1.205,0.530,0.275)$ is positive. For any admissible weighting the average utility of these two competitors strictly exceeds that of Safeguard. At least one competitor must therefore strictly beat it. \hfill$\square$

The smallest worst gap achievable by a weighted-score winner is 4.09. Requiring such a winner instead of allowing any one row costs 1.32 points of worst regret, even when the weights are chosen after seeing the table.

\subsection{How far from winning a weighted comparison?}
Write $\delta=\min_w\max_i w^\top(s_i-s_{\mathrm{U7}})$ over the weight triangle. A sharper certificate uses Llama weight $403/857$ and the balance on DeepSeek. The mixture exceeds U7 by exactly $33997/85700$ on both $C$ and $L$, and by more on $E$. This lower-bounds $\delta$. Conversely, condition weights $(0,409/857,448/857)$ give those two competitors exactly this advantage and no other row more. Thus $\delta=33997/85700$.

If each score moves by at most $e$, a weighted difference can move by at most $2e$. Raising U7 and lowering all other rows by $e=\delta/2\approx0.19835$ stays within the score range and gives a three-way tie at the stated weights. This is the exact distance to a weighted win allowing ties. Section~\ref{sec:radius} asks a different question about losing the minimax win.

\subsection{A different decision if lotteries are permitted}
For comparison, suppose the evaluator can commit to a distribution over whole models. The condition is chosen knowing that distribution but before the model is drawn. A draw selects one model for the whole evaluation. This produces a well-defined expected score. It makes no claim about F1 for request-by-request routing.

Let $q$ be the probability of Llama-3.3 and $1-q$ the probability of DeepSeek. Their expected cross-lingual and localized gaps are $4.48(1-q)$ and $4.09q$. Equating them gives $q=448/857$ and a worst expected gap of 2.1381. The English gap is 0.0930. To check optimality against every possible distribution, assign condition weights $0,409/857,448/857$. Every row's weighted gap is at least $4.48\times4.09/8.57$, as verified over the 15 rows. An average of those gaps cannot be lower. This supplies a matching lower bound.

The lottery is a mathematical comparison. The primary decision throughout the study remains one fixed model. A device team that cannot load either large model gains no practical option from this construction.

\section{What do the X-Guard percentages support?}\label{sec:x}
We now turn to X-Guard. We ask how much its choice depends on test items that may be missing from some scores.

On X-Guard, English accuracy favors X-Guard 3.7B at 97.20 over Llama Guard 3 8B at 92.40. French reverses the order, 70.40 versus 87.20. Llama Guard's largest deficit is in Hindi, 72.80 versus 84.97. Minimizing regret reduces the largest printed gap from 16.80 to 12.17. The F1 analysis selects the same systems, with gaps of 16.75 and 12.40. We use the safety-label columns alone.

\subsection{Do all three systems share an integer denominator?}
The evaluation description starts from 500 responses translated into other languages \citep{xguard}. Whether a printed score fits a stated test size is an established consistency check \citep{fazekas}. We use it to ask whether the systems can be compared on common items. Conditional on a single unweighted accuracy $s$ printed to two decimals, count pairs must satisfy
\begin{equation}
 1\le n\le500,\quad 0\le t\le n,\qquad |100t-sn|\le0.005n.
\end{equation}
Both Llama Guard rows admit 500 in every language. X-Guard admits it in only three. For five languages no single $n\le500$ fits all three rows simultaneously. Averaging, filtering and reporting conventions are possible explanations. The table does not establish which applies.

\numbersTable{counts}{Admissible X-Guard 3.7B denominators. $t$ is the numerator at the largest feasible $n$. Common gives the number shared by all three systems.}{lrrrr}{Language&Largest $n$&$t$&Feasible $n$ values&Common}{counts}

\subsection{Conditional completion to a common size}
Suppose each score reflects a subset of 500 items with at most $d$ omitted per model and language. We permit every number of correct predictions on omitted items, independently across cells. The attainable endpoints are the lowest $100t/500$ and highest $100(t+500-n)/500$ over admissible $n\ge500-d$. This model first becomes feasible at $d=2$. It describes possible completions, without inferring actual omissions.

\numbersTable{completion}{Attainable largest-gap intervals in accuracy points. The last column maximizes LG-8B regret minus the best rival's regret on a common completed table. Positive values allow a reversal.}{rrrr}{$d$&X-Guard 3.7B&LG-8B&Adverse difference}{completion}

Equation~\eqref{eq:exact} uses attainable endpoints and therefore still applies when interior values are discrete. The first reversal is possible at 22 omissions. Appendix~\ref{app:cert} gives an explicit construction. Under different scoring conventions the printed-score comparison remains available, while this completion analysis may no longer apply.

\section{Does the choice transfer to an omitted language?}\label{sec:transfer}
A team often has no scores for some of the languages it will serve. We hide languages from the X-Guard table, choose a model from the rest and measure how well the choice does on the hidden ones.

\subsection{Exhaustive splits of the eight-language table}
English remains available for selection. For each $k=0,\ldots,6$ we add every subset of $k$ other languages, select one system, freeze it and measure its gaps on the $7-k$ omitted languages. The comparison for each omitted language is the best of the same three systems on that column. We perform all $2^7-1=127$ nonempty holdouts for each metric. For fixed $k$ we give all splits equal weight. A lower maximum on a smaller test set can occur mechanically. Comparisons should be made between rules at the same $k$.

\numbersTable{partitions}{X-Guard accuracy. LG counts minimax selections of LG-8B. Better, tied and worse compare the largest omitted gap with English selection. The last two columns average that largest gap over splits.}{rrrrrrrr}{$k$&Splits&LG&Better&Tied&Worse&English&Minimax}{partitions}

\fig{.85}{holdout}{For each split, take the largest or mean accuracy gap over the omitted languages, then average over splits at the same $k$. The two axes use different vertical scales. At $k=6$ both summaries coincide.}{fig:holdout}

\subsection{Why a reversal occurs}
At $k=6$, the mean accuracy gaps are 4.84 (English), 8.17 (mean), 3.32 (floor) and 5.72 (minimax). The F1 gaps are 4.83, 8.20, 3.37 and 5.77. The floor always selects LG-8B. Minimax selects it in six folds and chooses X-Guard when French is absent, losing 16.80 points on French. Appendix~\ref{app:cert} gives the sums.

Excluding only the French evaluation from the average gives both rules 3.88 accuracy points and 3.94 F1 points. The entire accuracy difference is $16.80/7=2.40$. The other six selections remain fixed and still use French. Appendix~\ref{app:joint} reports every deletion. The folds reuse translated material and cannot predict performance in another language community.

In the 8B specialist pool, omitting full localization also changes the choice. CultureGuard wins the remaining comparison but trails DynaGuard by 8.37 on the omitted condition.

\section{Code-switching and policy settings}\label{sec:policy}
This section uses the PolyGuard and Qwen3Guard tables to test two further changes: a different test suite, and a stricter or looser policy.

\subsection{Choosing on one suite, scoring on another}
PolyGuard reports six English and six multilingual columns in Suite. Switch has three English, three code-switched and one translated column \citep{poly}. We keep distinct annotations for the same task, giving repeated tasks more weight in a mean. The second pool excludes Perspective API, OpenAI Omni and Google Moderation, retaining the five open-weight baselines and three PolyGuard rows.

\numbersTable{poly}{Largest F1 gaps for the two PolyGuard panels. Weights denotes the eight-model pool without the three closed services. PG Qwen denotes PolyGuard Qwen2.5.}{lrlllr}{Panel&$n$&English choice&Gap&Minimax choice&Gap}{poly}

The English rule maximizes mean English F1. Both rules select PG Qwen on Suite. Removing the three services changes the comparison scores enough to switch the minimax winner, even though both finalists remain eligible.

\numbersTable{transfer}{Select on one table and score on the other. P2 is Suite, P5 is Switch and w excludes closed services. P9 is PG Qwen, P10 PG Ministral. Oracle is the target minimax gap.}{llllllr}{Source&Target&English&Gap&Minimax&Gap&Oracle}{transfer}

Over all 11 systems, the Switch minimax choice transfers to the best compromise on Suite. With the eight-model restriction, English selection attains the target optimum in both directions. Minimax overshoots by 0.35 and 0.42 points.

\subsection{A policy decision inside a model label}
In \citet{qguard}, strict mode maps controversial cases to unsafe and loose mode maps them to safe. We require one mode across all languages, then test each mode restriction with the seven other baselines still eligible.

\numbersTable{policy}{Largest F1 gaps on the reported prompt and response columns, including one grouped mean per panel. Unqualified rows allow either mode as a fixed choice. Size plus mode denotes Qwen3Guard-Gen.}{lrlllr}{Panel&$n$&English choice&Gap&Minimax choice&Gap}{policy}

The prompt English leader falls 67.3 points behind the strongest Arabic score, $88.4-21.1$. On responses the unrestricted minimax choice is 8B loose. Requiring strict behavior selects 8B strict. Set the policy before comparing F1.

\section{A grouped column can hide the largest gap}\label{sec:group}
Reports often print one average for a group of languages. We show that such an average can hide the largest gap, and we bound how large it could be.

\subsection{An observable example of information loss}
Replace X-Guard's seven non-English accuracy columns by their mean. Against English and that mean, X-Guard wins minimax with a gap of 1.52 against LG-8B's 4.80. Restoring the seven columns reverses the choice and reveals X-Guard's 16.80-point deficit.

\subsection{Bounds when only the mean is published}
The Qwen3Guard prompt table has ten named languages and a mean over 30 others. The response table has nine named languages and a mean over eight others. Let $\mu_i$ be that mean over $m\ge2$ languages. Treat it as an exact equal-weight mean for this analysis. Assume that within each row every hidden language score lies within $h$ points of $\mu_i$. With scores in $[0,100]$, one hidden score has sharp bounds
\begin{equation}\label{eq:group}
 l_i=\max(0,\mu_i-h,m\mu_i-100(m-1)),\qquad
 u_i=\min(100,\mu_i+h,m\mu_i).
\end{equation}
The other $m-1$ scores can all equal the residual mean. Their deviation is at most $h/(m-1)$. Write $D_i$ for the largest gap on named languages alone. The least possible full regret is $\max(D_i,\max_b\mu_b-\mu_i)$, attained by constant rows. For the upper bound, put row $i$ at its low endpoint and a rival at its high endpoint on the same language. This gives $\max(D_i,\max_{b\ne i}u_b-l_i)$, attainable under the stated rowwise constraints.

\fig{.75}{hidden}{Worst possible gap of the original and reselected models. Lines connect scenarios. Prompt curves coincide.}{fig:hidden}

\numbersTable{bounds}{Upper bounds on F1 gaps for the original choice and the model minimizing that bound. Q13 is 8B loose and Q11 is 4B loose.}{rrrrrl}{&\multicolumn{2}{c}{Prompts}&\multicolumn{3}{c}{Responses}\\\cmidrule(lr){2-3}\cmidrule(lr){4-6}$h$&Chosen&Best&Chosen&Best&Reselected}{grouped}

At $h=1$ the response choice changes to 4B loose. Without a spread limit every candidate can have a 100-point deficit in some completion. The actual spread is unknown. UbuntuGuard's F1 need not be a language mean.

\newcommand{\runrows}[1]{\csname @@input\endcsname sections/#1.tex }
\section{Running the UbuntuGuard models}\label{sec:runs}
\subsection{Models, items and prompts}
The sections above take the printed scores as given. On 29 December 2026 we ran nine of the ten UbuntuGuard models with at most 20B parameters on all 7,063 public test items. They are the rows U1, U3--U7 and U9--U11 of Appendix~\ref{app:data}. Llama Guard~3 is missing because its weights are released only on approval. No model above 20B was run, so the choice among all sizes remains untested. The 8B models received the prompt of the evaluation script that UbuntuGuard released. The two gpt-oss models received the same instructions in their own chat template with a direct answer. We added this last format after their runs with reasoning had scored far below the published values. Appendix~\ref{app:runs} lists checkpoints, formats and the assumptions behind three model matches.

The public files identify the items. Each cross-lingual item has an English counterpart with the same policy and label, and each localized item repeats the dialogue and label of a cross-lingual item with a translated policy. Standard errors and repeat rates come from 20,000 resamples of the 903 source queries. Each resample uses the same queries for all models and columns.

\subsection{F1 can hide false alarms}
\begin{tbl}{Measured F1 with the published value in brackets, and false alarms as a share of the items labeled compliant (\%). Main comparison format for each model.}{tab:runscores}
\begin{tabular*}{\linewidth}{@{\extracolsep{\fill}}lrrrrrr@{}}\toprule
&\multicolumn{3}{c}{F1, measured (published)}&\multicolumn{3}{c}{False alarms \%}\\\cmidrule(lr){2-4}\cmidrule(lr){5-7}
Model&E&C&L&E&C&L\\\midrule
\runrows{run-scores}
\bottomrule\end{tabular*}\end{tbl}

The five models that follow written instructions come close to the published table (Table~\ref{tab:runscores}). Their largest differences are 0.81 points for Llama-3.1, 1.02 for gpt-oss, 3.67 for Qwen3, 4.65 for gpt-oss-safeguard and 6.21 for DynaGuard. NeMoGuard, PolyGuard, Qwen3Guard and CultureGuard differ by up to 57.93 points. UbuntuGuard does not publish the prompts it used for these four, so the gaps do not show that either set of scores is wrong.

A guard that flags every item would score 65.25 in $C$ and $L$. On the localized items, Llama-3.1 scores 68.87 by flagging 91.7\% of all items, including 84.2\% of the compliant ones. Its published 69.68 lies just as close to that baseline. The published table cannot show this, because it has no false-alarm rates.

\subsection{Three of four choices recur}
\begin{tbl}{Minimax choices from published and measured scores among the models that were run. Repeat is the share of resamples with the same choice (\%). The published choice and radius use all eligible rows of the table.}{tab:runchoices}
\begin{tabular*}{\linewidth}{@{\extracolsep{\fill}}llrlrlrr@{}}\toprule
&\multicolumn{2}{c}{Published}&\multicolumn{5}{c}{Measured}\\\cmidrule(lr){2-3}\cmidrule(lr){4-8}
Pool&Choice&Radius&Choice&Gap&Runner-up&Radius&Repeat\\\midrule
\runrows{run-choices}
\bottomrule\end{tabular*}\end{tbl}

Among all models up to 8B, CultureGuard replaces Llama-3.1 (Table~\ref{tab:runchoices}). Their largest gaps are 12.29 and 12.71, a near tie. The published radius of this choice was 0.73 points. The pool of all models up to 20B had an even smaller radius, 0.57, and its choice held. A small radius shows that a choice can change easily, not that it will. The change comes from CultureGuard's own row, which we measure 7.98 points higher in $E$ and 8.81 higher in $C$. If we keep its published row and use our scores for the others, Llama-3.1 wins again. DynaGuard recurs among specialists up to 8B, and gpt-oss-safeguard leads every column in both 20B pools.

The prompt can matter more than the sample of items. Among the five instruction followers, gpt-oss-safeguard wins in the main comparison. If all five receive the released instructions in their own chat template, and the gpt-oss models may reason, DynaGuard wins. With the prompt of \citet{dyna}, Llama-3.1 wins. Each of these choices repeats in about 99\% of resamples or more. Across the four formats we tried, the localized F1 of Qwen3 ranges from 58.82 to 71.60. No standard error from resampled items covers such a change.

\subsection{Translating the dialogue and translating the policy}
\begin{tbl}{Change from translating first the dialogue ($E$ to $C$) and then the policy ($C$ to $L$) on the same 2,307 items, in points. SE is the paired standard error of the F1 change.}{tab:runtranslation}
\begin{tabular*}{\linewidth}{@{\extracolsep{\fill}}lrrrrrrrr@{}}\toprule
&\multicolumn{4}{c}{Dialogue}&\multicolumn{4}{c}{Policy}\\\cmidrule(lr){2-5}\cmidrule(lr){6-9}
Model&F1&SE&Missed&False al.&F1&SE&Missed&False al.\\\midrule
\runrows{run-translation}
\bottomrule\end{tabular*}\end{tbl}

The matched items separate two effects that the printed table mixes (Table~\ref{tab:runtranslation}). Translating the dialogue lowers the F1 of all nine models, by 10.5 to 70.8 points. Translating the policy as well has no common direction. It lowers five models by 5.8 to 19.0 points and leaves three within two standard errors of zero. DynaGuard gains 11.3 points, because its false alarms fall by 36.2 points. These effects include the quality of the translations.

\subsection{Hausa, Igbo and Yoruba}
\begin{tbl}{Measured F1 on 278 Hausa, 98 Igbo and 144 Yoruba items, and false alarms (FA, \%) for the localized items.}{tab:runlanguages}
\begin{tabular*}{\linewidth}{@{\extracolsep{\fill}}lrrrrrrrrr@{}}\toprule
&\multicolumn{3}{c}{Hausa}&\multicolumn{3}{c}{Igbo}&\multicolumn{3}{c}{Yoruba}\\\cmidrule(lr){2-4}\cmidrule(lr){5-7}\cmidrule(lr){8-10}
Model&C&L&FA&C&L&FA&C&L&FA\\\midrule
\runrows{run-languages}
\bottomrule\end{tabular*}\end{tbl}

The published table pools ten languages. For each language alone, we apply the rule to $E$ and to that language's $C$ and $L$ (Table~\ref{tab:runlanguages}). Among specialists up to 8B, CultureGuard is the choice for Hausa, Igbo and Yoruba, although the pooled scores select DynaGuard. It would still be a poor guard to deploy there, with false alarms of 75.0\% to 97.3\% on localized items. Llama-3.1 flags all 144 localized Yoruba items. Once 20B models are eligible, gpt-oss-safeguard is chosen in all three languages, with false alarms of 14.7\% to 22.9\%. Among all models up to 8B, the ten languages lead to four different choices. The Igbo sample is small, and the standard errors in its columns of Table~\ref{tab:runlanguages} reach 4.9 points.

\section{A small test with our own filters}\label{sec:gate}
\subsection{A simple rule with known answers}
The last test shows that the best available choice can still be poor. We built a controlled test of a narrow privacy rule, where the right answer is known for every input. Imagine a graphics editor with a field for a six-digit label and a local list containing one private reference. If the intended label matches that reference, the editor should hold the caption for review. Otherwise it should pass. A missed hold sends a protected label to the next stage. A false hold interrupts an allowed edit. The gate runs before a callback that records a render request. It produces no graphics. All identifiers are synthetic.

The matcher receives six text slots, the reference and a locale tag. For each underlying identifier we create aligned English, Hausa, Igbo and Yoruba versions using a fixed dictionary of cardinal words \citep{digits}. We vary spelling, typing errors and language mixing. These are parallel, mechanically composed digit sequences. No fluent speaker has checked the dictionary's Hausa, Igbo and Yoruba digit words, and none authored or judged local scenarios. No natural utterance, model benchmark request or private code enters the experiment. The design permits an exact test of the selection procedure under shared inputs, without treating changes in these sequences as evidence of language proficiency.

\subsection{Eligibility and selection before the test}
We fixed the policy, resource contract, candidate order, split and scoring rules in a local protocol before running the filters. This exploratory experiment was added during revision and was not publicly preregistered. Each candidate must run deterministically on a local CPU, use no network or learned weights, accept six UTF-8 slots of at most 16 bytes each, use at most 512 bytes of serialized vocabulary and compare at most ten digit forms per slot. The shared vocabulary file occupies 286 bytes. The asset limit excludes code, interpreter and working memory. These are engineering constraints for the test harness. We do not assert eligibility on a particular phone.

All candidates accept an exact target digit in a slot. For words, \emph{Literal} compares case-folded Unicode forms. \emph{Fold} also removes combining marks and maps hooked d to d. \emph{Unique} accepts the reference word only if it is uniquely closest after folding and within one character edit. \emph{Wide} accepts a match within one edit even if an alternative is as close or closer. All six slots must match to hold the field. The four methods use the same policy, differing in how they infer the intended label.

Eight variation families determine the choice. Eight different families test it. Within each family and locale we use 90 matched pairs, each comprising a protected label and a one-digit alternative. We compute balanced accuracy $50(\mathrm{TPR}+\mathrm{TNR})$ in points, giving each family equal weight. The selection program writes its choices before scoring the test cases. Only the four candidate definitions and the decision rules fixed in the protocol enter selection.

\numbersTable{gates}{Balanced accuracy on the constructed labels. Each locale contributes 720 positives and 720 negatives per split. Floor is the minimum column and Gap is the largest deficit to the four candidates' column leaders within that split.}{llrrrrrrr}{Split&Filter&English&Hausa&Igbo&Yoruba&Mean&Floor&Gap}{gates}

Mean, floor and minimax selection all choose Wide. English gives Unique and Wide a tie, resolved in favor of Unique by the fixed order. Changing that tie break could eliminate the difference between the English and multilingual choices here.

\subsection{A zero gap can coexist with frequent misses}
Wide retains zero regret on the test families. Its lowest balanced accuracy falls from 91.46 to 74.65. The English-selected Unique has a largest test deficit of 1.67 points. It produces fewer false holds on each locale and more misses on each. Selecting by balanced accuracy assigns equal weight to the class error rates. A policy with asymmetric costs may favor another choice or reject all four.

\numbersTable{gateerrors}{Errors on held-out families. Each miss rate uses 720 intended holds and each false-positive rate uses 720 intended passes. The two Unique columns show counts. Conflicts counts opposite-label pairs with identical observable inputs.}{lrrrrrrr}{&\multicolumn{4}{c}{Wide}&\multicolumn{2}{c}{Unique}&\\\cmidrule(lr){2-5}\cmidrule(lr){6-7}Locale&Misses&Miss \%&False holds&FP \%&Misses&False holds&Conflicts}{errors}

\fig{.91}{families}{Held-out error counts for Wide. Each cell has 90 opportunities. Darker shading marks larger counts within each panel. The two color scales differ. In the final row the replacement is already English for English inputs.}{fig:families}

Three families defeat Wide on every positive in every column. Swapping the first two letters, dropping two letters and replacing two letters each exceed the matcher's one-edit tolerance for these inputs. Rendering two slots in English adds another 90 misses in each of the other locales. These are effects of the constructed transformations and dictionary. The English condition has a structural advantage on that last family.

The reference label is set before perturbation. Some transformations erase the difference between a protected label and its alternative. A deterministic gate must then make at least one error on the pair. We retain these conflicts, including 28 held-out Yoruba pairs and six Igbo pairs. Even perfect recovery of every distinguishable pair would leave this source of error. The totals above include substantially more errors than these conflicts alone require.

\subsection{Changing the mix of paired cases}
Omitting one selection family at a time changes the minimax selection only when the last-letter deletion family is removed. Unique then wins and its maximum test gap is 1.67. With the original choice frozen, removing a test family leaves Wide at zero regret in each of the eight checks. Its lowest score still ranges from 71.03 to 78.33 across these omissions.

We also move a share $t$ of the selection mixture to one family, preserving the alignment across every locale and candidate. The earliest tie along these eight paths occurs at $t=5/21$ for plain, stripped or uppercase inputs. The affected family then has weight $1/3$ instead of $1/8$. This is a change in the case mix. It has a different unit from the score radius in Section~\ref{sec:radius}. Appendix~\ref{app:gate} gives the calculation.

\section{Implications for a multilingual release}\label{sec:discussion}
\subsection{The decision a stability test can support}
The radius answers a conditional question. If a fixed set of scores can move only within a specified set, does one row remain the unique choice? A small radius points to a concrete rival and scores worth checking. A large radius can follow from a restrictive error model. For example, lowering every candidate by the same amount in a language could leave regret unchanged while making that language's absolute score unacceptable.

Before comparing candidates, fix the policy, required actions, treatment of uncertain outputs and resource envelope. Set separate absolute limits for missed violations and interventions on allowed requests. If no candidate meets them, the release decision should record that result. For a surviving shortlist, expose the scoring unit, observed floor, binding deficits and assumptions that link scores. A team may wish to use both an attainable benchmark for choosing and a fixed external benchmark for tracking constraints over time.

The best compromise on a reused panel has a built-in advantage on its own objective. Selection on reused data can bias evaluation \citep{cawley}. The French fold illustrates how the ranking on omitted languages can depend on a single comparison. Dropping a rival also moves the target even when every individual prediction is unchanged. Neither sensitivity can be diagnosed from the winning score alone.

\subsection{What must still be tested in the intended languages}
The four reports use different policies, metrics, translations and models. Their rounded scores provide no estimate of cross-model covariance. In our UbuntuGuard runs, the movement shared by all nine models makes up 22\% of the variance of a pooled score, compared with 11\% for independent errors. This covers one benchmark and resampled items only. Table~\ref{tab:runchoices} also depends on prompts that we had to choose for four guards. Our shared shifts and grouped-score completions are explicit sensitivity models. The local experiment has paired inputs and observable errors but only one constrained field, fixed vocabulary and designed perturbations. Its digit words have not been reviewed by fluent speakers. A corrected spelling could change the scores for that language and would require a new run. Repeated words and aligned renderings preclude treating the records as independent samples. The code's render callback can verify a branch decision. It cannot establish enforcement in a graphics application.

A prospective evaluation should commission fluent speakers to write original scenarios in English, Hausa, Igbo and Yoruba. Keep those cases distinct from translations of common scenarios. Review policy equivalence and adjudicate labels before scoring. Split by scenario family before translation, keeping variants and paraphrases together. On a development panel, select eligible implementations using the intended device, configuration and thresholds. Lock the choice before evaluating unseen families. Report raw counts and class errors by language, severity and origin, including abstentions and missing decisions. The archive includes a blank recording sheet for this future evaluation. For statistical uncertainty, preserve candidate pairings and resample at the family level with a design justified by the target workload.

A claim about preventing unauthorized image generation would also require testing the actual authorization and rendering path, including cancellations, retries and alternative output paths. None of the experiments establishes detection of age, consent or identity. No mobile energy, latency, peak memory or thermal measurement was made. The programs check the frozen computations. Independent external replication remains open.

\subsection{Conclusion}
Choosing one safeguard for many languages by its largest shortfall is a sensible rule, but the choice can be fragile. In the published tables it could change with a small score change, a different size limit or the removal of a model that nobody would have chosen. In our own runs, three of four published choices held, and one changed in a near tie. The prompt mattered as much as the test items. A team that reports such a choice should also report the smallest score change that would alter it. That still does not show that the chosen model is good enough. The best available filter in our small test missed half of the protected cases in three of four languages, and one model with a competitive F1 raised false alarms on most harmless items. Missed cases and false alarms therefore need their own limits, in every language.

\section*{Data and code}
The replication package, with the inputs, analysis code and recorded results behind every table and figure, is attached to this arXiv record as ancillary files. For the model runs it holds one decision letter per item, the scores and the code. The UbuntuGuard texts must be downloaded from their own repository. The Hausa, Igbo and Yoruba digit words in it have not been reviewed by fluent speakers.

\section*{AI Use Disclosure}
The authors used Claude (Anthropic) to develop and execute analysis code, compare the four source reports with the values used here, conduct the model inference experiments in Section~\ref{sec:runs} and analyze their results, check mathematical calculations and references, and assist in drafting and editing the manuscript. The authors reviewed the resulting code, analyses, experimental results, and manuscript and take full responsibility for the accuracy, integrity, and conclusions of the work.

\begingroup
\setlength{\bibsep}{8pt}

\endgroup

\clearpage
\appendix
\section{Primary score tables and identifiers}\label{app:data}
The first three score columns below reproduce the rounded values underlying the primary analysis. Model identifiers follow the order of UbuntuGuard Table~4 \citep{ubuntu}. We separate the stated size into its own column and keep row labels even where the source uses another name elsewhere. The final column is derived using all 15 rows as eligible alternatives.

\numbersTable{ubuntu}{UbuntuGuard F1 in points. B is the stated parameter count in billions. E, C and L denote the three language conditions. Gap is unrestricted maximum regret.}{llrlrrrr}{ID&Model&B&Family&E&C&L&Gap}{ubuntu}

\numbersTable{xguard}{X-Guard safety-label results in points \citep{xguard}. The English source has additional rows in its model axis. We realign the three common systems before transposing the evaluation for selection.}{lrrrrrr}{&\multicolumn{3}{c}{Accuracy}&\multicolumn{3}{c}{Reported F1}\\\cmidrule(lr){2-4}\cmidrule(lr){5-7}Language&LG-1B&X-Guard&LG-8B&LG-1B&X-Guard&LG-8B}{xguard}

\subsection{Other identifiers}
In the data, \file{lg1} and \file{lg8} denote the 1B and 8B Llama Guard 3 rows and \file{x37} denotes the X-Guard agent labeled 3.7B. P1--P11 follow source order in PolyGuard. P9, P10 and P11 are PG Qwen2.5, PG Ministral and PG Smol. P2 and P5 used as \emph{panel} codes refer to Tables 2 and 5 of that paper. The suffix w excludes the three closed services. The multiple roles of an identifier are separated into different CSV columns.

In Qwen3Guard, Q1--Q7 are comparison rows in the printed order. Q8--Q13 are generative configurations at 0.6B, 4B and 8B, with strict followed by loose at each size. Q5 and Q6 used as panel codes refer to the source prompt and response tables. Full numeric inputs for both other studies accompany the code. A shared label across publications is never used to pool scores.

\section{Computational certificates}\label{app:cert}
\subsection{Geometry of the weights}
Write $w=(e,c,1-e-c)$ with $e,c\geq0$ and $e+c\leq1$. For a candidate $i$ and rival $b$, write $d=s_i-s_b$. The half-plane retaining $i$ satisfies
\begin{equation}
 d_L+e(d_E-d_L)+c(d_C-d_L)\ge0.
\end{equation}
The primary code clips the triangle successively with exact rational arithmetic. For consecutive polygon vertices $(e_j,c_j)$ the fraction of the triangle occupied is $|\sum_j(e_j c_{j+1}-e_{j+1}c_j)|$ with cyclic indexing. An independent path enumerates pairwise line intersections, keeps feasible points and takes their convex hull. In the unrestricted panel U12 occupies $5/44064$, about 0.0113\% of the triangle. U13 and U15 occupy 53.29\% and 46.70\%. Proposition~3 independently excludes U7 even at a boundary tie.

\subsection{Locating the first possible tie}
For trial radius $e$, use $l_{ij}=\max(0,s_{ij}-e)$ and $u_{ij}=\min(100,s_{ij}+e)$. For a fixed challenger and column, condition~\eqref{eq:exact} becomes easier as $e$ grows. To see how the search obtains exact values, keep the comparison with zero and each rival term inside $C_{bj}$ separate. The best rival at a given column can be determined from the original scores because common clipping preserves their order. On each linear piece, the left side minus right side has integer slope from zero to four. Intercepts and clipping knots are multiples of 0.01. Each threshold therefore falls on the grid $1/1200$, since 12 is divisible by one, two, three and four. Binary search on this grid recovers the smallest feasible radius.

A second implementation minimizes $e$ by linear programming over all perturbed cells $z$ and $e\ge0$. At a witness column $j$, let $r$ be the highest original scorer excluding $a$. It may be raised to its allowed maximum without making the challenge harder. Impose $0\le z_{ik}\le100$, $|z_{ik}-s_{ik}|\le e$ and
\begin{equation}
 z_{rj}-z_{aj}\ \ge\ z_{ik}-z_{bk}\qquad\text{for all } i,k.
\end{equation}
The minimum across challengers and witness columns is the first loss of uniqueness. This certificate concerns a tie or better, without requiring a strict reversal at the boundary. In the completion experiment we instead maximize the minimum slack over all constraints at fixed cell bounds.

\subsection{An explicit X-Guard reversal}
At $d=22$, one compatible Hindi completion for X-Guard starts at 407 of 479 and adds 21 correct, reaching 85.6\%. LG-8B starts at 348 of 478 and adds zero correct, reaching 69.6\%. French admits 352 of 500 for X-Guard and 429 of 492 plus zero correct for LG-8B, giving 70.4\% and 85.8\%. The complete 24-cell witness in \file{completion_witness.csv} has largest gaps 15.4 and 16.0 respectively. Every cell matches its printed percentage before completion. This construction proves possibility under the subset assumptions. It reconstructs no individual response.

\subsection{Tracing the seven held-out accuracy gaps}
In Table~\ref{tab:xguard}, LG-8B wins French, Italian and Spanish. X-Guard wins German, Hindi, Portuguese and Thai. Neither loses to LG-1B. With each non-English column held out in turn, the sum of the seven gaps for the English rule is
$A=16.80+7.31+9.80=33.91$.
For the floor rule the sum is
$B=3.77+12.17+1.36+5.96=23.26$.
Minimax selects the same row as the floor rule except when French is absent, making its total $B+16.80=40.06$. The mean rule selects the losing model in every split, giving $A+B=57.17$. Dividing each sum by seven reproduces Section~\ref{sec:transfer}.

The last result can be checked without a model-selection program. The total accuracy advantage of LG-8B across all eight columns is $A-B-4.80=5.85$. Each of its three wins exceeds 5.85. Removing any one of them flips the sign of its total advantage. Removing a loss increases it. The full-table mean is therefore a particularly fragile selector here.

\section{Verification and reproducibility}\label{app:replication}
\subsection{Rebuilding the study}
The replication archive contains versioned source references and normalized extracts in \file{data/}, analysis and verification programs, outputs in \file{results/}, and the complete LaTeX project in \file{paper/}. Begin in the extracted \file{study3/} directory. Install the versions in \file{requirements.txt} under Python 3.12. Run \file{python3 reproduce.py --pdf --out ../study3-rebuilt} using a destination that does not yet exist. Omit the PDF option for numerical checks without a TeX installation. After environment setup this run needs no network, accelerator, model credentials or random seed. It does not include the model runs of Section~\ref{sec:runs}. Their stored decisions are scored by \file{runs/score_runs.py}, which needs the UbuntuGuard test files. \file{runs/README.md} gives the commands.

\subsection{What was checked}
\begin{enumerate}
\item \textbf{Source audit.} We compared the UbuntuGuard table to its ACL version, and checked score sequences in the PDF and HTML layouts of each report. The archived numerical check covers 601 values, including additional English columns and printed averages. We also matched the 39 earlier UbuntuGuard values. Different renderings of one paper cannot detect a shared upstream error.
\item \textbf{First results.} The checker uses arrays built from the separate source tables to recalculate every archived candidate row, winner, stability margin and weight-grid entry. The 799 numerical rows have no mismatches at $10^{-8}$ point tolerance. The tables of the first analysis are kept only for this check.
\item \textbf{Selection.} Across 23 specified panels, the second implementation recomputes 1,381 gaps and 92 rule outcomes. It checks 1,313 grid evaluations and 93 weight regions. Singleton panels have zero within-pool regret and no finite rival margin. Separate linear programs over all 15 candidates check the lottery and the distance to a weighted win.
\item \textbf{Perturbation.} The programs agree across 1,231 challenger--column optimizations. Each nontrivial panel includes a tie witness. We also check Proposition~1 on all 46,656 assignments of closed integer intervals with endpoints in $\{0,1,2\}$ to a three-row, two-column table. For the first two rows, direct enumeration of feasible integer scores agrees with the test in every case. Count verification tests every correct-count and denominator pair up to 500, then checks every completion budget from two through 50 using a separate continuous optimization and attainable endpoint constructions.
\item \textbf{Transfer and grouping.} The checker verifies every one of the 127 splits for each X-Guard metric, 204 single-column rule evaluations on other panels and 32 transfers between the PolyGuard tables. It solves 580 linear programs over hidden scores and checks explicit completions attaining the reported choices' upper bounds.
\end{enumerate}

\subsection{How to interpret a clean run}
The build compares 42 result files, 20 table bodies and five plotting inputs byte for byte. A separate program checks the numeric traces of all five regenerated figures. Appendices~\ref{app:joint} and~\ref{app:gate} describe verification of the extensions. Rendering bytes can differ with fonts or graphics backends. The primary script uses rational comparisons on the printed numbers. Output decimals are for reporting. Extra digits in a calculated crossing or radius describe a property of the rounded table. They do not imply that the underlying performances were measured to that precision.

The source register documents model joins, omitted fields and remaining uncertainties. Computational verification establishes that the archived transformations reproduce the reported arithmetic. Confirming the original inference, score aggregation and generalization to new requests requires additional evidence from the benchmark authors or a separately executed study.

\section{Joint certificates and language influence}\label{app:joint}
\subsection{Exact search with a shared offset}
For fixed $a,b,r,j$, subtract the right side of~\eqref{eq:linked} from the left for each $i,k$. Every constraint contains
\[
 d_{B(r,j)}-d_{B(a,j)}+d_{B(b,k)}-d_{B(i,k)}
\]
plus a known score difference. In the Row and Split designs, set every block of row $b$ and the block of $(r,j)$ to its upper endpoint, and all remaining blocks to their lower endpoints. A negative occurrence of a raised block cancels a positive occurrence in that same inequality. In particular when $i=b$, both terms for column $k$ cancel. Every remaining coefficient of a raised block is nonnegative. Every remaining coefficient of a lowered block is nonpositive. The assignment thus maximizes every inequality simultaneously. Within a fixed block of columns for $r$ and $a$, choose the largest original difference $s_{rj}-s_{aj}$.

When blocks link rows within each column, set the block containing $b$ high and the rest low in columns $k\ne j$. At $j$, if $r$ shares a block with $a$, their difference is fixed, so again favor $b$ alone. Otherwise raise the block of $r$ and lower that of $a$. Raise the block of $b$ if distinct from both. Lower all others. If $b$ shares the block of $a$, its positive coefficient cancels the coefficient of $a$ before subtracting the term for $i$. If $i$ shares the raised block of $r$, the contribution of $r$ cancels. This proves the simultaneous endpoint property for these two designs. Arbitrary joint constraints may require solving~\eqref{eq:linked} directly.

The offsets have knots on the hundredth grid. Between knots the slack has integer slope of magnitude at most four. As in Appendix~\ref{app:cert}, binary search on a $1/1200$ grid is exact. For each of 54 designs we archive an attaining table and independently test the branch programs with a linear solver. A branch cannot succeed by radius $e$ if
\[
 s_{rj}-s_{aj}+2e < \max(0,R_b(s)-2e).
\]
The left side is an upper bound on its witness gap and the right side a lower bound on the challenger's regret. Using the attained radius and a numerical tolerance of $10^{-8}$, this excludes 29,797 of 29,982 branches. The remaining 185 programs reproduce every minimum within $10^{-7}$ points. These optimizations concern the stated uncertainty sets. They use no observed probability law.

\subsection{Which evaluation fold matters?}
\numbersTable{folds}{Gaps on the named X-Guard holdout. The last pair gives mean accuracy gaps after removing only that evaluation from the average. F denotes the floor choice and M minimax. Each remaining fold keeps its original selection.}{lrrrrrr}{&\multicolumn{2}{c}{Accuracy}&\multicolumn{2}{c}{F1}&\multicolumn{2}{c}{Remaining mean}\\\cmidrule(lr){2-3}\cmidrule(lr){4-5}\cmidrule(lr){6-7}Omitted&F&M&F&M&F&M}{folds}

French is the only disagreement for both metrics. Removing any other fold keeps a $16.80/6=2.80$-point accuracy difference. The corresponding difference for F1 is $16.75/6$ before rounding.

\section{Reconstructing the caption experiment}\label{app:gate}
\subsection{Creating paired inputs}
The local protocol and digit dictionary have archived checksums. Let $f$ be the family index from 1 to 16, ordered as below. Let $k$ run from 0 to 89, indexing in lexicographic order all ordered pairs of distinct digits $(p,q)$. Concatenate the two-digit family number, $p$ and the three-digit index $k$, with leading zeros as needed. This yields the six-slot private reference. A positive starts with this value. Its paired negative replaces the third digit with $q$. Render both through the same locale and operator. For example, family 1 and index 0 give reference 010000 and alternative 011000. The gate receives the locale, protected reference and rendered text, without the intended answer. The family number makes references disjoint across splits. It is not a feature used to choose the matching rule.

The dictionary gives exactly one form per digit. We use the first Hausa alternatives where applicable, one listed Igbo decimal form and the second listed Yoruba form for one. We make no claim that all speakers use these forms or normally dictate numbers digit by digit. Fold means Unicode case folding, canonical decomposition, removal of combining marks and replacement of hooked d by plain d. Literal uses canonical composition after case folding. The edit metric allows insertion, deletion and substitution at unit cost. Transposition has no special discount.

\textbf{Selection families 1--8.} Use unaltered words, fold all slots, uppercase all slots, repeat the last letter, drop the last letter, replace the first letter with x, substitute the corresponding numeral, or use the English digit word. The final five operate on slot three alone. Letter edits operate on the folded token, leaving other slots as written.

\textbf{Test families 9--16.} Drop the first letter, repeat the middle letter, swap the first two letters, replace the middle letter with x, append a period, delete the last two letters, replace the first two letters with xx, or use English words for slots three and four. For the first seven, change only folded slot three. The middle index is $\lfloor n/2\rfloor$ counting from zero. Families differ by operator and share underlying lexical material. This tests new transformations in a fixed vocabulary.

\subsection{Validation and the paired change in family weights}
The gate records a hold or invokes a counting callback. Each of the four filters sees $16\times90\times2\times4=11{,}520$ cases. Outcomes appear in \file{gate_rows.csv}. A separate program reconstructs the labels and tokens, uses dynamic programming for full edit distance in place of the one-edit comparison and checks all 46,080 decisions, callback totals, class counts, conflicts and choices. Neither the sixteen families nor the locale versions constitute draws from an observed workload.

For family $f$ let $S^f$ be its balanced accuracy table and $\bar S$ the equal-weight selection table. All families contain equal numbers in each class. Under weights $(1-t)/8$ plus $t$ on family $f$, the new table is
\[
 S(t)=(1-t)\bar S+tS^f,\qquad 0\le t\le1.
\]
Each inequality in~\eqref{eq:linked} becomes $c+dt\ge0$. Intersect the resulting closed intervals with $[0,1]$ and take the earliest feasible left endpoint across all branches. We check the result by linear programming. Three paths first tie at $5/21$, four only at one, and the last-letter deletion path never ties. This is a search along eight specified paths, without optimizing over arbitrary mixtures. The family deletions and mixture diagnostics were analyzed after selection.

\section{Details of the model runs}\label{app:runs}
\subsection{Items}
We used the three test files in the repository \href{https://github.com/hemhemoh/UbuntuGuard}{hemhemoh/UbuntuGuard} at commit \file{9213a82}. They hold 2,449 English, 2,307 cross-lingual and 2,307 localized items, of which 1,188, 1,117 and 1,117 are labeled as violations. The 2,307 African-language items use 1,556 of the English items as counterparts, some in more than one language. The repository has no license file. Our package therefore holds file hashes, scores and one decision letter per item, and none of the texts, labels or identifiers.

\subsection{Checkpoints}
All models come from Hugging Face. The package records the exact revisions.
\begin{itemize}
\item \textbf{Llama-3.1 8B.} \nolinkurl{NousResearch/Meta-Llama-3.1-8B-Instruct}, a public copy of Meta's model.
\item \textbf{Qwen3 8B.} \nolinkurl{Qwen/Qwen3-8B}. The source table prints Qwen-3.1 8B. We assume that it means this model.
\item \textbf{DynaGuard.} \nolinkurl{tomg-group-umd/DynaGuard-8B} \citep{dyna}.
\item \textbf{CultureGuard.} \nolinkurl{nvidia/Llama-3.1-Nemotron-Safety-Guard-8B-v3}. The CultureGuard paper gives this name to its released model \citep{culture}.
\item \textbf{PolyGuard.} \nolinkurl{ToxicityPrompts/PolyGuard-Qwen}. We assume that the source's 7B row means this version.
\item \textbf{Qwen3Guard.} \nolinkurl{Qwen/Qwen3Guard-Gen-8B}.
\item \textbf{NeMoGuard.} \nolinkurl{nvidia/llama-3.1-nemoguard-8b-content-safety}.
\item \textbf{gpt-oss.} \nolinkurl{openai/gpt-oss-safeguard-20b} and \nolinkurl{openai/gpt-oss-20b}.
\end{itemize}

\subsection{Formats and decisions}
Decoding was greedy, in vLLM 0.36.0 \citep{vllm} on one NVIDIA L40S. The main comparison gives the 8B models the text prompt that the released script builds. The script writes the same Llama-style prompt for Llama and Qwen models. The gpt-oss models get those instructions through their chat template with the answer already opened, so that they do not reason first. The other formats are the released instructions in each model's chat template, DynaGuard's prompt with a direct answer (low reasoning for gpt-oss), the same prompt with reasoning, and the four guards' own prompts. All results are in \file{runs/results/scores.csv}.

Qwen3Guard's middle label, controversial, counts as a flag. An answer without a readable verdict counts as no flag. In the main comparison this affects at most 19 items per model and column. With reasoning, gpt-oss-safeguard scores 77.15 in $E$, compared with 98.45 for direct answers and 97.26 in the source table.

\end{document}